\documentclass[11pt]{article}

\usepackage[]{acl}

\usepackage{times}
\usepackage{latexsym}

\usepackage[T1]{fontenc}

\usepackage[utf8]{inputenc}

\usepackage{microtype}

\usepackage{inconsolata}

\usepackage{graphicx}
\usepackage{amsmath}
\usepackage{amssymb}
\usepackage{booktabs}

\usepackage{booktabs}
\usepackage{multirow}
\usepackage[table]{xcolor}
\usepackage{graphicx}
\usepackage{xcolor}
\usepackage{tikz}                     
\usepackage[framemethod=tikz]{mdframed}

\usepackage{colortbl}
\usepackage{etoolbox}
\usepackage{makecell}
\usepackage{multirow}
\usepackage{xspace}
\usepackage{spverbatim}
\AtBeginEnvironment{spverbatim}{\small}
\usepackage{paralist}
\usepackage{microtype}
\usepackage{soul}
\usepackage{setspace}
\usepackage{array}
\usepackage{setspace}
\usepackage{titletoc}
\usepackage{hyperref}
\definecolor{appendixboxbg}{HTML}{F5F4F1}   
\definecolor{appendixboxline}{HTML}{BDB8B0} 
\definecolor{SkyBlue}{RGB}{135,206,235}      
\definecolor{PaleGreen}{RGB}{152,251,152}    
\definecolor{Apricot}{RGB}{251,206,177}      
\definecolor{Lavender}{RGB}{230,230,250}     
\definecolor{Peach}{RGB}{255,218,185}        
\definecolor{Mint}{RGB}{189,236,182}         
\definecolor{Stone}{RGB}{200,200,200}        
\definecolor{Steel}{RGB}{188,200,215}        

\newcolumntype{s}{>{\columncolor{SkyBlue!10}}c}
\newcolumntype{m}{>{\columncolor{Mint!10}}c}
\newcolumntype{a}{>{\columncolor{Apricot!10}}c}
\newcolumntype{z}{>{\columncolor{Lavender!10}}c}
\newcolumntype{t}{>{\columncolor{Peach!10}}c}
\makeatletter
\def\adl@drawiv#1#2#3{%
        \hskip.5\tabcolsep
        \xleaders#3{#2.5\@tempdimb #1{1}#2.5\@tempdimb}%
                #2\z@ plus1fil minus1fil\relax
        \hskip.5\tabcolsep}
\newcommand{\cdashlinelr}[1]{%
  \noalign{\vskip\aboverulesep
           \global\let\@dashdrawstore\adl@draw
           \global\let\adl@draw\adl@drawiv}
  \cdashline{#1}
  \noalign{\global\let\adl@draw\@dashdrawstore
           \vskip\belowrulesep}}
\makeatother

\newcommand{\bdelta}[2]{%
  \textbf{#1}%
  \rlap{\kern0.2em\textsuperscript{\scriptsize\textbf{(#2$\downarrow$)}}}%
}

\usepackage[most]{tcolorbox}

\usepackage{tabularx}
\usepackage{longtable}
\usepackage{arydshln}

\title{DiffDiag: Diffusion-Guided Symptom Inquiry for LLM-based \\Medical Consultation}

\author{
\normalsize
\textbf{Jianlei Wang\textsuperscript{1,2,5}\thanks{These authors contributed equally to this work.},}
\textbf{Enming Wang\textsuperscript{1,5}\footnotemark[1],}
\textbf{Kangjun Liu\textsuperscript{1,5}\footnotemark[1],}
\textbf{Jiasheng Si\textsuperscript{1,5},}
\\
\normalsize
\textbf{Hongjiao Guan\textsuperscript{1,5},}
\textbf{Muyun Yang\textsuperscript{3},}
\textbf{Guoqiang Chen\textsuperscript{4},}
\textbf{Wenpeng Lu\textsuperscript{1,2,5}\thanks{Corresponding author.}}
\\
\normalsize
\textsuperscript{1}Key Laboratory of Computing Power Network and Information Security, Ministry of Education,
\\
\normalsize
Shandong Computer Science Center (National Supercomputer Center in Jinan),
\\
\normalsize
Qilu University of Technology (Shandong Academy of Sciences), Jinan, China
\\
\normalsize
\textsuperscript{2}Shandong Academy of Artificial Intelligence, Jinan, China
\\
\normalsize
\textsuperscript{3}School of Computer Science and Technology, Harbin Institute of Technology, Harbin, China
\\
\normalsize
\textsuperscript{4}The First Affiliated Hospital of Shandong First Medical University,
\\
\normalsize
Shandong Provincial Qianfoshan Hospital, Jinan, China
\\
\normalsize
\textsuperscript{5}Shandong Provincial Key Laboratory of Computing Power Internet and Service Computing,
\\
\normalsize
Shandong Fundamental Research Center for Computer Science, Jinan, China
\\
\normalsize
\texttt{jianlei.wang.qlu@gmail.com,}
\texttt{wenpeng.lu@qlu.edu.cn}
}

\begin{document}
\maketitle
\begin{abstract}
Medical Consultation (MC) aims to automate symptom inquiry and disease diagnosis through multi-turn doctor-patient interactions. Existing MC methods mainly rely on reinforcement learning-based (RL) policy optimization or autoregressive symptom generation, but they still face challenges in large and sparse symptom spaces. RL-based methods are sensitive to reward design and exploration quality, while autoregressive generation imposes a linear order on symptoms that may not naturally follow a fixed sequence. Meanwhile, recent LLM-based methods often diagnose diseases through free-form generation, which may introduce verbalization bias and unstable predictions. To address these limitations, we propose \textbf{DiffDiag}, a diffusion-guided framework for LLM-based medical consultation. DiffDiag models symptom inquiry as state-conditioned relevance estimation, where a latent diffusion generator denoises symptom representations and selects informative symptoms for inquiry. For disease diagnosis, DiffDiag probes internal LLM representations with a linear classifier instead of relying on output-level disease verbalization. Experiments on three real-world MC datasets show that DiffDiag improves both symptom acquisition and disease diagnosis over representative baselines, while maintaining a very small number of trainable parameters.\footnote{Our code and datasets can be found at \url{https://github.com/xiaoyaoiii/DiffDiag}.}
\end{abstract}

\section{Introduction}

\begin{figure}[t]
	\centering
	\includegraphics[width=0.9\linewidth]{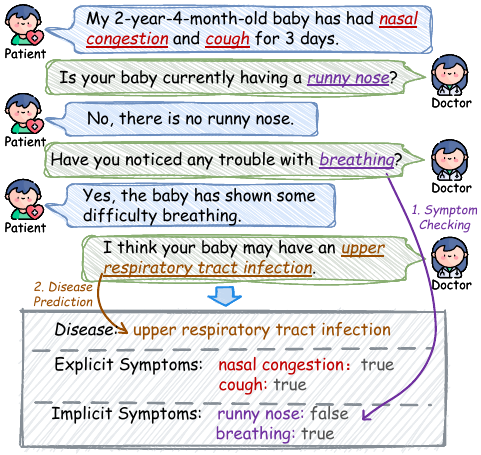}\\
    \caption{An example of the Medical Consultation (MC) task. Given the patient's initial self-reported symptoms, the AI doctor iteratively asks about additional symptoms, updates the explicit and implicit symptom evidence, and finally predicts the target disease based on the collected evidence.}
	\label{fig:mc_example}
    \vspace{-4mm}
\end{figure}

In real-world medical consultation, patients usually present with incomplete and evolving symptom information, while doctors need to progressively collect additional clinical evidence through multi-turn interactions before making a reliable diagnosis~\cite{teixeira2021interplay, tu2025towards, wang2025healthq}. This evidence-seeking nature inspires the recent interest in Medical Consultation (MC), which aims to automate symptom inquiry and disease diagnosis with AI-driven medical agents~\cite{hou2023mtdiag, jia2025ddo, li2025two, lai2026doctorr}. As illustrated in Figure~\ref{fig:mc_example}, an MC system first inquires about additional symptoms based on the patient's self-reported information, and then predicts the disease using the collected explicit and implicit symptom evidence.

Most existing MC methods model the consultation process through either reinforcement learning-based (RL) policy optimization or generation-based symptom modeling~\cite{shi2024medical}. 
RL-based methods formulate symptom inquiry as a sequential decision-making problem and learn inquiry policies through interaction~\cite{zhong2022hierarchical, yan2023efficient, zhao2024haiformer}, but they usually require carefully designed rewards to balance symptom inquiry and disease diagnosis in large and sparse symptom spaces. 
Generation-based methods reformulate symptom inquiry or diagnosis as symptom sequence generation conditioned on previously observed symptoms~\cite{chen2022diaformer, chen2023dxformer}. 
However, their autoregressive generation process forces symptom inquiry into a linear order, although relevant symptoms may not have a natural sequence. 
In addition, recent LLM-enhanced MC methods~\cite{chen2025cod, xu2026dxdirector} often rely on free-form output generation for disease prediction, which may not fully exploit diagnostic signals encoded in internal LLM representations.

Although great advancements have been achieved, existing MC methods still face three major gaps in symptom inquiry and disease diagnosis.
Gap 1: \textit{RL-based methods optimize symptom inquiry as discrete actions over large symptom spaces, making the learned policies sensitive to reward design and exploration quality.}
In practice, effective diagnosis requires dynamically adjusting inquiries according to instant patient responses, while RL methods often rely heavily on delayed rewards, which may be data-inefficient and unstable in sparse medical scenarios.
Gap 2: \textit{generation-based methods often formulate symptom inquiry as autoregressive symptom sequence generation, imposing a strict linear order on symptom acquisition.}
In practice, disease-related symptoms usually do not follow a fixed order, and several symptoms can be useful under the same evidence state. Therefore, a left-to-right generation process may make later inquiries overly dependent on earlier local predictions, leading to error propagation.
Gap 3: \textit{existing LLM-based MC methods often perform disease diagnosis through free-form output generation, leading to less stable diagnostic predictions.}
In practice, useful diagnostic signals may be encoded in internal LLM representations but not faithfully verbalized in the final output, making direct generation less stable for disease discrimination.

This paper addresses the above gaps by proposing \textbf{DiffDiag}, a diffusion-guided framework for LLM-based medical consultation. DiffDiag simulates multi-turn interactions between an AI doctor and a patient agent, and uses a latent diffusion symptom generator for symptom inquiry. Specifically, the generator maps the current consultation state into a continuous latent symptom space, performs iterative denoising to estimate symptom relevance scores, and selects informative symptoms for follow-up inquiry. For disease diagnosis, DiffDiag extracts internal LLM representations and predicts the target disease with a probe classifier once the diagnostic confidence reaches a predefined threshold or the maximum number of turns is reached. In this way, DiffDiag integrates diffusion-guided symptom inquiry with representation-based disease diagnosis for effective evidence acquisition and diagnostic prediction. Experiments on multiple medical consultation benchmarks show that DiffDiag improves both symptom inquiry and disease diagnosis while maintaining a small trainable parameter scale. The main contributions of this work are summarized below:

\par\vspace{0mm}
\begin{itemize}
  \setlength{\itemsep}{2pt}
  \setlength{\parskip}{2pt}
  \setlength{\topsep}{2pt}
    \item We propose \textbf{DiffDiag}, a diffusion-guided framework for LLM-based medical consultation. To the best of our knowledge, this is the first attempt to introduce diffusion modeling into symptom inquiry for LLM-based medical consultation.

    \item We design a state-conditioned latent diffusion symptom generator, which estimates relevance scores over the full symptom space through iterative denoising and supports stable symptom selection under sparse evidence.

    \item We introduce a probing-based diagnostic module that predicts diseases from internal LLM representations, and conduct extensive experiments on multiple real-world MC datasets to demonstrate that DiffDiag improves symptom inquiry and disease diagnosis with a very small number of trainable parameters.
\end{itemize}

\begin{figure*}[t]

	\centering
	\includegraphics[width=0.9\linewidth]{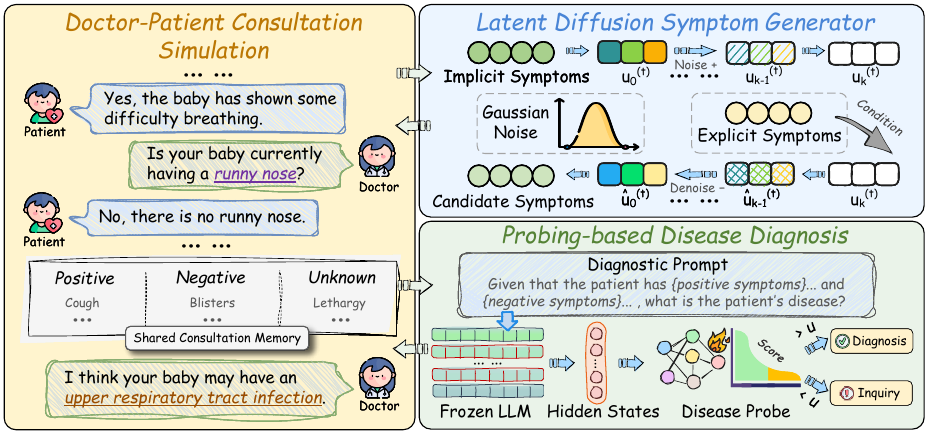}\\
    \caption{Architecture of DiffDiag. The \textit{Doctor-Patient Consultation Simulation} module maintains shared consultation memory through multi-turn interactions; the \textit{Latent Diffusion Symptom Generator} denoises latent symptom representations to select informative inquiries; and the \textit{Probing-based Disease Diagnosis} module probes frozen LLM hidden states to predict the disease or trigger further inquiry.} 
	\label{figure:main}
    \vspace{-4mm}
\end{figure*}

\section{Related Work}

\paragraph{Medical Consultation.}
Existing research on Medical Consultation (MC) can be broadly divided into three major directions:

\textit{Reinforcement learning-based inquiry} modeling formulates MC as a sequential decision-making problem~\cite{jia2025ddo, yan2023efficient}, where an agent learns to inquire about symptoms and decide when to diagnose through interaction rewards.
\textit{Generation-based diagnosis modeling} reformulates automatic diagnosis as symptom sequence generation, enabling models to capture symptom dependencies and jointly optimize symptom acquisition and disease prediction~\cite{chen2022diaformer}.
\textit{LLM-based consultation frameworks} leverage the reasoning and medical knowledge of large language models for history taking, uncertainty-aware planning, multi-agent collaboration, or dual-decision optimization~\cite{chen2025cod, xu2026dxdirector}.

However, existing methods mostly model symptom inquiry through discrete policy optimization or autoregressive symptom generation, leaving limited ability to generate stable diagnostic inquiry trajectories in a continuous latent space.

\paragraph{Diffusion Models.}
Existing research on diffusion models can be broadly divided into three major directions:

\textit{General diffusion-based generation} learns complex data distributions through a forward noising process and a reverse denoising process, and has achieved remarkable success in image generation, controllable generation, and representation learning~\cite{ho2020denoising, song2020score, liu2026alignment}.
\textit{Diffusion models for discrete sequence generation} extend diffusion models from continuous visual data to discrete textual or symbolic sequences by operating in latent embedding spaces, using non-autoregressive denoising, or designing rounding strategies to recover discrete tokens. These studies show the potential of diffusion models as an alternative to autoregressive generation for sequential decision or generation tasks~\cite{austin2021structured, gong2023diffuseq, yang2026survey}.
\textit{Diffusion models for trajectory and behavior modeling} apply diffusion-based generation to sequential behaviors, such as recommendation, time-series modeling, and decision-making, where the goal is to model an entire latent trajectory rather than predict each step independently~\cite{rasul2021autoregressive, janner2022planning, wang2023diffusion, wang2026diffsbr}.

However, existing diffusion-based sequence models are mainly designed for text, recommendation, and time-series tasks, while their use in LLM-based medical consultation remains underexplored.

\section{Problem Definition}

Given a medical consultation record $P=\{S^{exp},S^{imp},d^{*}\}$, $S^{exp}$ denotes the explicit symptoms initially reported by the patient with their statuses, $S^{imp}$ denotes the implicit symptoms elicited through follow-up inquiries with their statuses, and $d^{*}$ denotes the ground-truth disease label. Each patient response is denoted as $r\in\{1,-1,0\}$, where $1$, $-1$, and $0$ indicate presence, absence, and unknown status, respectively. All symptoms constitute the universal symptom set $\mathcal{S}=\{s_1,\ldots,s_m\}$, and all diseases constitute the candidate disease set $\mathcal{D}=\{d_1,\ldots,d_n\}$.
At the $t$-th interaction, given the current evidence state $E_{t-1}$, the AI doctor selects an unobserved symptom $a_t\in\mathcal{S}$ to inquire about. After receiving the patient response $r_t$, the valid evidence is updated as:
\begin{equation}
E_t=S^{exp}\cup\{(a_i,r_i)\mid 1\leq i\leq t,\ r_i\neq 0\}.
\end{equation}
Unknown responses do not provide valid diagnostic evidence and are therefore excluded from $E_t$. The multi-turn consultation process is recorded as:
\begin{equation}
\tau=\{(a_1,r_1),\ldots,(a_T,r_T)\},
\end{equation}
where $r_i\in\{1,-1,0\}$, $T\leq L$, and $L$ is the maximum number of inquiry turns. Given the final evidence $E_T$, the MC system predicts a disease $\hat{d}\in\mathcal{D}$. The objective is to acquire informative symptom evidence and correctly identify the ground-truth disease $d^{*}$.

\section{Methodology}

As shown in Figure~\ref{figure:main}, we propose \textbf{DiffDiag}, a diffusion-guided framework for LLM-based medical consultation. DiffDiag consists of three modules: \textit{Doctor-Patient Consultation Simulation}, \textit{Latent Diffusion Symptom Generator}, and \textit{Probing-based Disease Diagnosis}. Given the patient's self-reported symptoms, DiffDiag maintains a shared consultation memory of observed symptoms. At each turn, the memory is encoded and fed into the latent diffusion symptom generator to estimate symptom relevance scores for inquiry. The Doctor Agent asks about the selected symptom, and the Patient Agent returns its status according to the patient profile. The updated evidence is then used by the probing-based diagnostic module to estimate the disease distribution. The consultation stops when the diagnostic confidence exceeds a predefined threshold or the maximum number of turns is reached.

\subsection{Doctor-Patient Consultation Simulation}

Medical consultation is naturally conducted as a multi-turn interaction between a doctor and a patient, where the doctor progressively collects symptom evidence through targeted inquiries. In DiffDiag, we simulate this process with a Doctor Agent and a Patient Agent operating over a shared consultation memory. This module maintains the evolving evidence state for symptom generation and records the diagnostic trajectory for subsequent disease prediction.

\subsubsection{Shared Consultation Memory}

To support iterative evidence acquisition, DiffDiag maintains a shared consultation memory that is updated after each doctor-patient interaction. The memory stores both the collected symptom evidence for disease diagnosis and the inquiry history for subsequent symptom generation.
At turn $t$, the shared memory is defined as:
\begin{equation}
\mathcal{M}_t=\{\mathcal{P}_t,\mathcal{N}_t,Q_t\},
\end{equation}
where $\mathcal{P}_t$ and $\mathcal{N}_t$ denote the positive and negative symptoms collected so far, respectively, and $Q_t$ denotes the set of symptoms that have already been observed or inquired. The memory is initialized with the explicit symptoms reported by the patient:
\begin{equation}
\mathcal{P}_0=\{s \in \mathcal{S} \mid (s,r)\in S^{exp},\ r=1\},
\end{equation}
\begin{equation}
\mathcal{N}_0=\{s \in \mathcal{S} \mid (s,r)\in S^{exp},\ r=-1\},
\end{equation}
\begin{equation}
Q_0=\{s \in \mathcal{S} \mid (s,r)\in S^{exp}\}.
\end{equation}

\subsubsection{Doctor-Patient Interaction}

At each turn, the Doctor Agent receives a candidate symptom set and selects one symptom $a_t$ for inquiry. The Patient Agent then returns the symptom status according to the patient profile. If the queried symptom is recorded in the medical consultation record, the Patient Agent directly returns its recorded status $r_t\in\{1,-1\}$, indicating presence or absence. Otherwise, the response is marked as unknown, denoted as $r_t=0$.

After receiving the patient response, DiffDiag updates the inquiry history as:
\begin{equation}
Q_{t+1}=Q_t\cup\{a_t\}.
\end{equation}
For valid symptom responses, the collected evidence is further updated as:
\begin{equation}
\small
(\mathcal{P}_{t+1},\mathcal{N}_{t+1})=
\begin{cases}
(\mathcal{P}_t\cup\{a_t\},\mathcal{N}_t), & r_t=1,\\
(\mathcal{P}_t,\mathcal{N}_t\cup\{a_t\}), & r_t=-1,\\
(\mathcal{P}_t,\mathcal{N}_t), & r_t=0.
\end{cases}
\end{equation}
If $r_t=0$, the symptom is only added to $Q_{t+1}$ and is not used as diagnostic evidence.

\subsection{Latent Diffusion Symptom Generator}

During medical consultation, the next symptom should be selected according to the currently collected evidence. However, the symptom space is usually large and sparse, making direct relevance estimation difficult. To address this, DiffDiag introduces a latent diffusion symptom generator, which maps the inquiry history into a latent consultation state and performs iterative denoising to estimate relevance scores over the symptom space.
\subsubsection{Latent Symptom Representation}

To predict informative symptoms, DiffDiag represents the current consultation state with a polarity-aware evidence-state vector and a binary inquiry-history vector.
At turn $t$, we first construct the polarity-aware evidence-state vector 
$\mathbf{e}_t\in\{-1,0,1\}^{m}$:
\begin{equation}
e_{t,i}=
\begin{cases}
1, & s_i\in \mathcal{P}_t,\\
-1, & s_i\in \mathcal{N}_t,\\
0, & \text{otherwise},
\end{cases}
\end{equation}
where $\mathcal{P}_t$ and $\mathcal{N}_t$ denote the collected positive and negative symptoms, respectively.
Here, $e_{t,i}=0$ indicates that symptom $s_i$ has not provided valid diagnostic evidence.

Meanwhile, we construct a binary inquiry-history vector
$\mathbf{q}_t\in\{0,1\}^{m}$:
\begin{equation}
q_{t,i}=
\begin{cases}
1, & s_i\in Q_t,\\
0, & \text{otherwise},
\end{cases}
\end{equation}
where $Q_t$ denotes all symptoms that have been observed or inquired about.
This vector records the inquiry history and helps distinguish unqueried symptoms from queried symptoms with unknown responses.

The latent inquiry state is then obtained by concatenating the evidence-state vector and the inquiry-history vector:
\begin{equation}
\mathbf{z}_t=\mathrm{Enc}_e([\mathbf{e}_t;\mathbf{q}_t]).
\end{equation}

\subsubsection{Forward and Reverse Diffusion}

Given $\mathbf{z}_t$, the diffusion generator estimates relevance scores over the symptom space. 
For each training record, we define the valid implicit symptom set:
\begin{equation}
\mathcal{I}=\{s_i \mid (s_i,r_i)\in S^{imp}, r_i\in\{1,-1\}\}.
\end{equation}
At the $t$-th training state, the target inquiry vector $\mathbf{y}^{(t)}\in\{0,1\}^{m}$ is:
\begin{equation}
y_i^{(t)}=
\begin{cases}
1, & s_i\in \mathcal{I},\ s_i\notin Q_t,\\
0, & \text{otherwise}.
\end{cases}
\end{equation}
Thus, $\mathbf{y}^{(t)}$ indicates which remaining symptoms are worth inquiring about, regardless of their polarities. 
We encode it as the clean latent target:
\begin{equation}
\mathbf{u}^{(t)}_0=\mathrm{Enc}_y(\mathbf{y}^{(t)}).
\end{equation}

The forward process adds Gaussian noise:
\begin{equation}
q(\mathbf{u}^{(t)}_k|\mathbf{u}^{(t)}_0)
=
\mathcal{N}(\mathbf{u}^{(t)}_k;\sqrt{\bar{\alpha}_k}\mathbf{u}^{(t)}_0,(1-\bar{\alpha}_k)\mathbf{I}),
\end{equation}
and the denoising network reconstructs the clean latent target conditioned on $\mathbf{z}_t$:
\begin{equation}
\hat{\mathbf{u}}^{(t)}_0
=
g_{\theta}(\mathbf{u}^{(t)}_k,k,\mathbf{z}_t).
\end{equation}
The training objective is:
\begin{equation}
\mathcal{L}_{diff}
=
\mathbb{E}_{k}
\left[
\left\|
g_{\theta}(\mathbf{u}^{(t)}_k,k,\mathbf{z}_t)-\mathbf{u}^{(t)}_0
\right\|_2^2
\right].
\end{equation}

During inference, the reverse process starts from $\mathbf{u}^{(t)}_K\sim\mathcal{N}(\mathbf{0},\mathbf{I})$ and denoises it conditioned on $\mathbf{z}_t$. 
The decoded output gives symptom-level inquiry scores:
\begin{equation}
\hat{\mathbf{y}}^{(t)}=\sigma(\mathrm{Dec}(\hat{\mathbf{u}}^{(t)}_0)).
\end{equation}
Symptoms in $Q_t$ are masked out, and the remaining symptoms are ranked for inquiry. 
The returned symptom status is then appended to the evidence prefix for the next turn.

\subsubsection{Training State Augmentation}

For each medical consultation record, we construct multiple partial consultation states from its explicit and implicit symptoms. Since implicit symptoms do not follow a fixed order, using the original record order may introduce unnecessary order bias. To reduce this bias and expose the generator to different evidence states, we randomly shuffle the implicit symptoms during training and create prefix states with lengths from $1$ to $l$. These augmented states provide diverse supervision for symptom relevance estimation without changing the original symptom labels.

\subsection{Probing-based Disease Diagnosis}

After each consultation turn, DiffDiag estimates whether the collected evidence is sufficient for disease diagnosis. 
Instead of directly asking the LLM to generate a disease name, we use its internal representation for discriminative diagnosis, inspired by the Semantic Capacity Asymmetry Hypothesis~\cite{li2026rethinking}, which suggests that evaluation tasks can often rely on compact internal representations rather than full free-form generation.

Given the current evidence $E_t$, we construct a diagnostic prompt and feed it into the frozen LLM. 
The hidden representation is extracted as:
\begin{equation}
\mathbf{h}_t=\mathrm{LLM}_{hid}(E_t).
\end{equation}
A logistic regression probe then predicts the disease distribution:
\begin{equation}
\mathbf{p}_t=\mathrm{softmax}(\mathbf{W}\mathbf{h}_t+\mathbf{b}),
\end{equation}
where $\mathbf{p}_t\in\mathbb{R}^{|\mathcal{D}|}$ denotes the diagnostic confidence over candidate diseases. 
Only the probe parameters $\mathbf{W}$ and $\mathbf{b}$ are trained, using cross-entropy loss with the ground-truth disease label $d^{*}$.

During inference, DiffDiag terminates the consultation once the maximum diagnostic confidence $\max_i p_{t,i}$ exceeds a predefined threshold $\delta$, where $p_{t,i}$ denotes the predicted probability of disease $d_i$ at turn $t$. 
If the confidence remains below $\delta$, DiffDiag continues symptom inquiry until reaching the maximum number of turns $L$. 
The final diagnosis is:
\begin{equation}
\hat{d}=d_{\arg\max_i p_{T,i}},
\end{equation}
where $T$ denotes the final consultation turn.

\section{Experiments}
We conduct extensive experiments to evaluate the performance of DiffDiag by answering the following key research questions: 
\vspace{-1mm}
\begin{itemize}
  \setlength{\itemsep}{1.5pt}
  \setlength{\parskip}{1.5pt}
  \setlength{\topsep}{1.5pt}
    \item[\textbullet] \textbf{RQ1}: Does DiffDiag outperform state-of-the-art baselines for medical consultation?
    \item[\textbullet] \textbf{RQ2}: Does the combination of diffusion-guided symptom inquiry and diagnostic probing improve the performance of DiffDiag?
    \item[\textbullet] \textbf{RQ3}: How well does diagnostic probing perform with representation models of different scales?
    \item[\textbullet] \textbf{RQ4}: How do different layers of the representation model affect diagnostic probing in DiffDiag?

\end{itemize}

\subsection{Datasets}

We evaluate DiffDiag on three real-world medical consultation datasets: DXY~\cite{xu2019end}, GMD~\cite{liu2024medcot}, and CMD~\cite{yan2023efficient}, with statistics summarized in Table~\ref{tab:dataset_statistics}. 
DXY is collected from online medical dialogues, whereas GMD and CMD are derived from electronic medical records. 
Each record contains the patient's initially reported explicit symptoms, implicit symptoms that can be elicited through follow-up inquiries, and the ground-truth disease label. 
Following previous MC studies, all methods start with the explicit symptoms and interact with a patient simulator to collect additional evidence before making the final diagnosis.

\subsection{Baselines and Implementation Details}
\textbf{Baselines}. 
We compare DiffDiag with representative baselines from two categories. 
\textit{(1) Traditional MC methods} include EBAD~\cite{yan2023efficient}, MTDiag~\cite{hou2023mtdiag}, HAIformer~\cite{zhao2024haiformer}, Diaformer~\cite{chen2022diaformer}, and DxFormer~\cite{chen2023dxformer}. 
EBAD learns symptom inquiry policies through reinforcement learning, while MTDiag jointly optimizes symptom inquiry and disease diagnosis in a multi-task framework. 
HAIformer incorporates human-AI collaboration for automatic diagnosis. 
Diaformer and DxFormer are generation-based diagnosis models, where Diaformer formulates diagnosis as symptom sequence generation and DxFormer further decouples symptom inquiry from disease prediction.
\textit{(2) LLM-based MC methods} include Direct Prompting (DP), UoT~\cite{hu2024uncertainty}, CoD~\cite{chen2025cod}, and DDO~\cite{jia2025ddo}. 
DP directly prompts the LLM to conduct symptom inquiry and disease diagnosis without training. 
UoT enhances information seeking through uncertainty-aware planning, while CoD guides LLMs to perform interpretable chain-of-diagnosis reasoning. 
DDO decouples symptom inquiry and disease diagnosis through multi-agent collaboration, and uses an external RL policy agent for inquiry action selection.

\begin{table}[t]
\centering
\small
\begin{tabular}{lrrrr}
\toprule
Dataset & \#MCRs & \#Diseases & \#Symptoms & Avg. \\
\midrule
DXY & 527 & 5 & 41 & 4.74 \\
GMD & 2,374 & 12 & 118 & 5.55 \\
CMD & 5,200 & 27 & 358 & 17.92 \\
\bottomrule
\end{tabular}
\caption{Statistics of the medical consultation datasets. \textit{\#MCRs} denotes the number of medical consultation records, and \textit{Avg.} denotes the average number of recorded symptoms per consultation record.}
\label{tab:dataset_statistics}
\vspace{-4mm}
\end{table}

\begin{table*}[t]
  \centering
  \small
  \setlength{\tabcolsep}{1.5pt}
  \renewcommand{\arraystretch}{1.15}
  \resizebox{0.85\textwidth}{!}{%
  \begin{tabular}{lssssaaaammmm}
    \toprule
    & \multicolumn{4}{c}{\textbf{DXY}}
    & \multicolumn{4}{c}{\textbf{GMD}}
    & \multicolumn{4}{c}{\textbf{CMD}} \\
    \cmidrule(lr){2-5}\cmidrule(lr){6-9}\cmidrule(lr){10-13}
        \textbf{Method}
    & \multicolumn{1}{c}{\textbf{DAcc}}
    & \multicolumn{1}{c}{\textbf{SRec}}
    & \multicolumn{1}{c}{\textbf{ATurn}}
    & \multicolumn{1}{c}{\textbf{Ttime/Rtime}}
    & \multicolumn{1}{c}{\textbf{DAcc}}
    & \multicolumn{1}{c}{\textbf{SRec}}
    & \multicolumn{1}{c}{\textbf{ATurn}}
    & \multicolumn{1}{c}{\textbf{Ttime/Rtime}}
    & \multicolumn{1}{c}{\textbf{DAcc}}
    & \multicolumn{1}{c}{\textbf{SRec}}
    & \multicolumn{1}{c}{\textbf{ATurn}}
    & \multicolumn{1}{c}{\textbf{Ttime/Rtime}} \\
    \midrule

    \rowcolor[rgb]{0.96, 0.95, 0.98}
    \multicolumn{13}{c}{\textit{Traditional Methods}} \\

    EBAD
    & 72.1 & 33.1 & 7.0 & 410m/1.2s
    & \underline{78.7} & 38.1 & 7.4 & 630m/1.3s
    & 64.1 & 20.1 & 9.0 & 1,800m/1.3s \\

    MTDiag
    & 71.8 & 75.4 & 9.9 & 58m/3.6s
    & 76.5 & 61.4 & 10.0 & 3m/3.7s
    & \underline{68.4} & \underline{42.4} & 10.0 & 8m/4.6s \\

    HAIformer
    & 74.7 & 53.0 & \underline{3.6} & 47m/0.4s
    & 76.5 & 20.0 & \textbf{1.4} & 278m/0.3s
    & 65.1 & 10.6 & \textbf{2.2}& 594m/0.4s \\

    Diaformer
    & 81.5 & \underline{78.1} & 9.7 & 2m/0.2s
    & 76.1 & 65.0 & 8.4 & 3m/0.2s
    & 62.8 & 41.3 & 9.9 & 16m/0.2s \\

    DxFormer
    & 79.6 & 77.7 & 9.9 & 1m/0.2s
    & 77.4 & \underline{66.7} & 10.0 & 4m/0.3s
    & 65.5 & 39.9 & 10.0 & 15m/0.3s \\

    \cdashlinelr{1-13}
   \rowcolor[rgb]{0.96, 0.95, 0.98}
    \multicolumn{13}{c}{\textit{LLM-based Methods}} \\

    DP (DeepSeek-V4)
    & 69.9 & 53.5 & 8.8 & --/8.7s
    & 66.5 & 57.3 & 9.7 & --/7.3s
    & 50.6 & 25.2 & 9.5 & --/6.9s \\

    DP (Qwen3.5-Flash)
    & 62.1 & 46.5 & 8.5 & --/3.6s
    & 64.4 & 53.9 & 9.0 & --/4.0s
    & 42.7 & 17.2 & 9.5 & --/5.0s \\

    UoT
    & 50.5 & 14.9 & \textbf{1.6} & --/3.8s
    & 41.0 & 22.0 & \underline{2.9} & --/9.0s
    & 16.3 & 5.7 & \underline{3.5} & --/22.6s \\

    CoD
    & 72.8 & 47.2 & 4.9 & --/13.4s
    & 75.3 & 39.6 & 4.3 & --/15.2s
    & 68.0 & 24.6 & 5.3 & --/22.8s \\

    DDO
    & \underline{81.6} & 65.2 & 9.6 & 752m/544.0s
    & 78.2 & 32.3 & 9.4 & 2,867m/741.0s
    & 62.7 & 25.4 & 10.0 & 6,410m/800.6s\\

    \textbf{DiffDiag (Ours)}
    & \textbf{82.5} & \textbf{81.4} & 10.0 & 2m/3.2s
    & \textbf{79.1} & \textbf{68.7} & 8.3 & 5m/3.0s
    & \textbf{69.7} & \textbf{47.8}& 9.4 & 30m/2.5s \\
\cdashlinelr{1-13}
    DiffDiag-MI
    & 83.5 & 89.6 & 7.9 & 2m/3.2s
    & 81.1& 77.8 & 8.1 & 5m/3.0s
    & 70.1& 52.3 & 8.1 & 30m/2.6s \\

    \bottomrule
  \end{tabular}}
\caption{Performance comparison on three medical consultation datasets. Best and second-best main results are highlighted in \textbf{bold} and \underline{underlined}. DiffDiag-MI is an exploratory multi-symptom variant. \textit{Ttime}/\textit{Rtime} denote total training time and per-case inference time; \textit{m}/\textit{s} denote minutes/seconds.}
  \label{tab:main}
  \vspace{-3mm}
\end{table*}

\noindent\textbf{Implementation Details}. 
For symptom generation, we use an AutoEncoder, a latent diffusion module, and a denoising DNN with the $x_0$ prediction objective, a linear-variance noise schedule, and 40 diffusion steps. 
During inference, our main model, \textit{DiffDiag}, asks the top-ranked symptom at each turn. 
We also evaluate a multi-symptom variant, \textit{DiffDiag-MI}, which asks up to two high-confidence symptoms with relevance scores above 0.8 in one turn. 
For diagnosis, we use frozen Qwen3-8B representations, reduce them to 256 dimensions with PCA, and train a logistic-regression probe with a confidence threshold of 0.85. 
All experiments are conducted on two NVIDIA RTX 5090 GPUs, with more details provided in Appendix~\ref{app:Additional_Experimental_Details}.

\begin{table}[t]
\centering
\small
\resizebox{1.0\linewidth}{!}{
\begin{tabular}{lccc}
\toprule
Method & DXY \#Params & GMD \#Params & CMD \#Params \\
\midrule
DxFormer	&9.5M   &9.6M	&9.8M \\
Diaformer	&21.7M	  &21.9M	&22.5M \\
DDO	        &40.4M	  &40.4M	  &40.9M \\
\textbf{DiffDiag (Ours)}	    &\textbf{0.21M}   &\textbf{0.26M}   &\textbf{0.49M}  \\
\bottomrule
\end{tabular}
}
\caption{Comparison of trainable parameter counts across different medical consultation datasets. The number of parameters is reported in millions.}
\label{tab:Params}
\vspace{-4mm}
\end{table}

\begin{table*}[t]
  \centering
  \small
   \setlength{\tabcolsep}{1.5pt}
  \renewcommand{\arraystretch}{1}
  \resizebox{0.8\textwidth}{!}{%
  \begin{tabular}{lssssaaaammmm}
    \toprule
    & \multicolumn{4}{c}{\textbf{DXY}}
    & \multicolumn{4}{c}{\textbf{GMD}}
    & \multicolumn{4}{c}{\textbf{CMD}} \\
    \cmidrule(lr){2-5}\cmidrule(lr){6-9}\cmidrule(lr){10-13}
    \textbf{Ablation}
    & \multicolumn{1}{c}{\textbf{DAcc}}
    & \multicolumn{1}{c}{\textbf{SRec}}
    & \multicolumn{1}{c}{\textbf{ATurn}}
    & \multicolumn{1}{c}{\textbf{Rtime}}
    & \multicolumn{1}{c}{\textbf{DAcc}}
    & \multicolumn{1}{c}{\textbf{SRec}}
    & \multicolumn{1}{c}{\textbf{ATurn}}
    & \multicolumn{1}{c}{\textbf{Rtime}}
    & \multicolumn{1}{c}{\textbf{DAcc}}
    & \multicolumn{1}{c}{\textbf{SRec}}
    & \multicolumn{1}{c}{\textbf{ATurn}}
    & \multicolumn{1}{c}{\textbf{Rtime}} \\
    \midrule

    \textbf{Main}
    & \textbf{82.5} & \textbf{81.4} & 10.0 & 3.2s
    & \textbf{79.1} & 68.7 & \textbf{8.3} & 3.0s
    & \textbf{69.7} & 47.8 & 9.4 & 2.5s \\

    \textit{w/o Diffusion}
    & 69.9 & 20.7 & 10.0 & 33.2s
    & 70.7 & 15.1 & 10.0 & 26.2s
    & 55.3 & 13.0 & 10.0 & 32.5s \\

    \textit{w/o Probe}
    & 75.0 & 57.3 & \textbf{6.7} & 0.3s
    & 69.0 & 42.3 & 9.5 & 0.1s
    & 66.3 & 26.8 & \textbf{7.3} & 0.2s \\

    \textit{MLP Generator}
    & 71.1 & 68.3 & 10.0 & 0.9s
    & 66.1 & 47.6& 10.0 & 1.3s
    & 57.9 & 31.5 & 10.0 & 2.4s \\

    \textit{Direct Diagnosis}
    & 59.6 & 81.4 & 10.0 & 1.1s
    & 50.2 & \textbf{73.5}& 10.0 & 1.9s
    & 41.0 & \textbf{50.9} & 10.0 & 7.1s \\

    \bottomrule
  \end{tabular}}
  \caption{Ablation study results on three medical consultation datasets. DAcc denotes diagnosis accuracy; SRec denotes the recall of implicit symptoms; ATurn denotes the average number of symptom inquiry turns; Rtime denotes the inference cost.}
  \label{tab:ablation_results}
  \vspace{-4mm}
\end{table*}

\subsection{Evaluation Metrics}

We evaluate all methods from three aspects: diagnostic accuracy, symptom acquisition quality, and consultation efficiency. 
\textit{Diagnostic Accuracy} (DAcc) measures the proportion of correctly predicted diseases. 
\textit{Symptom Recall} (SRec) measures the proportion of ground-truth implicit symptoms successfully acquired during consultation, reflecting the model's ability to collect clinically relevant evidence. DAcc and SRec are reported as percentages.
\textit{Average Turns} (ATurn) denotes the average number of inquiry turns before diagnosis, where fewer turns indicate higher consultation efficiency. 
We also report training time (\textit{Ttime}), runtime cost (\textit{Rtime}), and the number of trainable parameters (\textit{Params}) following prior work~\cite{wang2024beyond}.

\subsection{Overall Comparison (RQ1)}

The experimental results on medical consultation are summarized in Table~\ref{tab:main}. We have several observations.

First, traditional task-specific methods generally outperform prompting-based LLM methods in symptom acquisition and diagnosis accuracy. 
For example, Diaformer and DxFormer achieve higher SRec than DP, UoT, and CoD on most datasets. 
This is probably because traditional methods are directly trained on medical consultation data and can better capture symptom-disease associations, while prompting-based LLMs are not explicitly optimized for multi-turn symptom inquiry.

Second, DiffDiag achieves the best overall performance among the main comparison methods across the three datasets. 
Under the single-symptom inquiry setting, it obtains the highest DAcc and SRec on all datasets. 
For example, on DXY, DiffDiag achieves 82.5 DAcc and 81.4 SRec, outperforming all baseline methods. 
We further include DiffDiag-MI as an exploratory multi-symptom variant to examine whether the diffusion-based generator can model globally relevant symptoms within the current evidence state. 
By asking up to two high-confidence symptoms in one turn, DiffDiag-MI further improves DAcc and SRec while reducing ATurn on all datasets. 
For example, on DXY, DAcc increases from 82.5 to 83.5 and SRec from 81.4 to 89.6, while ATurn decreases from 10.0 to 7.9. 
Additional analyses on multi-symptom inquiry and diffusion steps are provided in Appendix~\ref{app:Additional_Experiments}, with qualitative examples in Appendix~\ref{app:Qualitative_Examples}.

Finally, DiffDiag achieves strong efficiency with very few trainable parameters. 
As shown in Table~\ref{tab:Params}, DiffDiag only trains 0.21M--0.49M parameters across the three datasets, far fewer than DxFormer, Diaformer, and DDO. 
Meanwhile, it requires much less training time than the RL-based DDO, such as 2m vs. 752m on DXY and 5m vs. 2,867m on GMD, while keeping runtime around 2.5s--3.2s. 
These results show that DiffDiag achieves strong symptom acquisition and diagnostic performance with a very small trainable parameter scale.

\subsection{Ablation Study (RQ2)}

To analyze the effectiveness of key components in DiffDiag, we compare it with four variants: 
(1) \textit{w/o Diffusion}, which removes the latent diffusion symptom generator and lets the LLM conduct symptom inquiry while retaining the diagnostic probe; 
(2) \textit{w/o Probe}, which replaces the diagnostic probe with an MLP classifier after diffusion-guided symptom inquiry; 
(3) \textit{MLP Generator}, which replaces the latent diffusion generator with an MLP-based symptom predictor; 
and (4) \textit{Direct Diagnosis}, which keeps diffusion-guided symptom inquiry but directly asks the LLM to generate the final disease prediction.

The results in Table~\ref{tab:ablation_results} show three main findings. 
First, diffusion-guided symptom generation is important for symptom acquisition. 
Removing the diffusion module causes a clear drop in SRec, while replacing it with an MLP also weakens the overall performance, showing that iterative denoising provides more effective symptom relevance estimation than simple neural prediction. 
Second, the diagnostic probe improves disease prediction. 
Replacing it with an MLP reduces DAcc, suggesting that internal LLM representations provide more discriminative diagnostic signals than symptom features alone. 
Third, direct LLM diagnosis is less reliable than hidden-state probing. 
Even with comparable or more acquired evidence, \textit{Direct Diagnosis} suffers a large decrease in DAcc, indicating that useful diagnostic signals may not be faithfully verbalized through free-form generation.

\begin{figure}[t] 
  \centering
  \includegraphics[width=\linewidth]{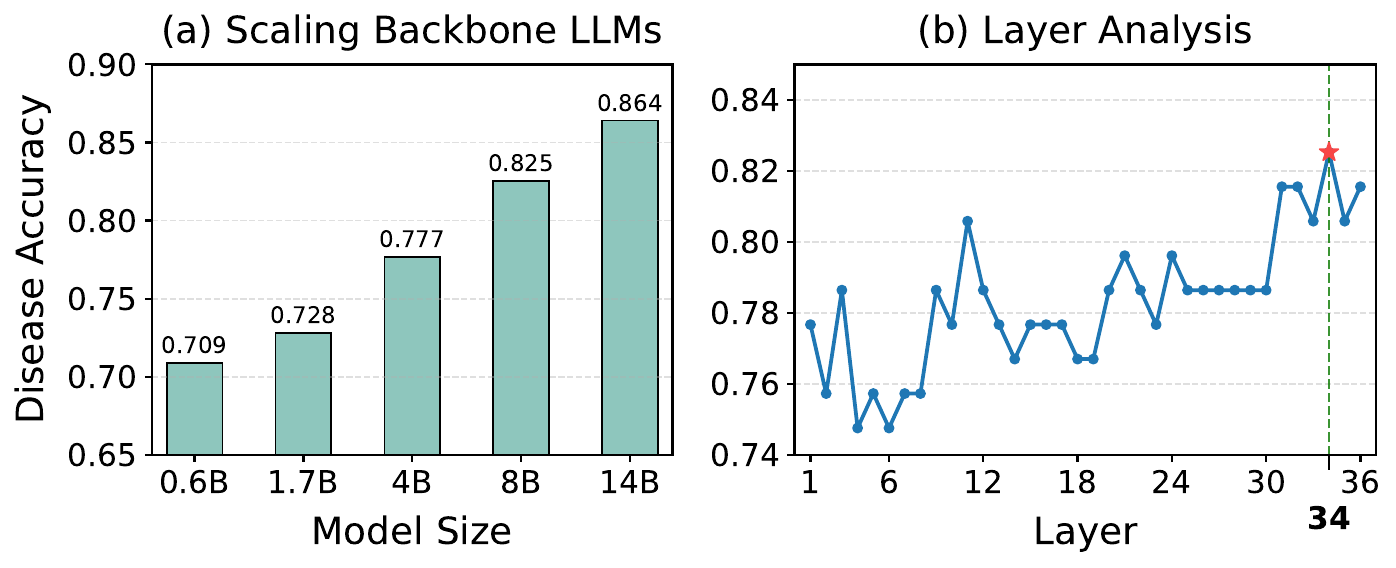}
  \vspace{-6mm}
  \caption{
    Performance comparison of DiffDiag on the Medical Consultation task of the DXY dataset, including backbone LLMs with different parameter scales and diagnostic probing at different hidden layers.
  }
  \label{fig:RQ34}
\vspace{-4mm}
\end{figure}

\subsection{Effectiveness of Representation Model Scale (RQ3)}

We conduct experiments on the DXY dataset to examine diagnostic probing with representation models of different scales, including 0.6B, 1.7B, 4B, 8B, and 14B parameters. As shown in Figure~\ref{fig:RQ34}(a), larger representation models generally achieve higher DAcc. In particular, the 0.6B and 1.7B variants perform relatively worse, while the 8B and 14B variants achieve stronger results, suggesting that richer hidden representations benefit diagnostic probing.

\subsection{Influence of Representation Layers (RQ4)}

We want to explore how hidden representations from different layers of the representation model affect diagnostic probing in DiffDiag. 
To this end, we extract representations from each layer of Qwen3-8B and evaluate their diagnostic performance on the DXY dataset. 
As shown in Figure~\ref{fig:RQ34}(b), deeper layers generally achieve higher DAcc than early and middle layers. 
This indicates that high-level representations contain more task-relevant clinical semantics for disease prediction.

\section{Conclusion}

Medical Consultation (MC) is challenging because it requires effective symptom acquisition and reliable disease prediction under incomplete patient evidence. This paper introduces \textbf{DiffDiag}, a diffusion-guided framework for LLM-based medical consultation. DiffDiag models symptom inquiry as state-conditioned relevance estimation, where a latent diffusion generator identifies informative symptoms for follow-up inquiry. For disease diagnosis, DiffDiag probes internal LLM representations instead of relying on free-form generation. Experiments on three real-world MC datasets show that DiffDiag improves both symptom acquisition and disease diagnosis with a very small number of trainable parameters. These results suggest that diffusion-guided inquiry and representation-based diagnosis offer an effective direction for LLM-based medical consultation. Future work will extend DiffDiag to more realistic clinical settings, such as multimodal patient records, longitudinal histories, and adaptive inquiry strategies.

\section*{Limitations}

Despite the encouraging results achieved by DiffDiag, several limitations remain. First, our experiments are conducted on three benchmark medical consultation datasets with patient simulators. Although this setting follows prior MC studies, it may not fully capture the uncertainty, ambiguity, and diversity of real doctor-patient interactions. Extending DiffDiag to real-world clinical dialogues with expert validation is an important direction for future work.

Second, due to computational constraints, our analysis of representation models is limited to model scales from 0.6B to 14B parameters. Exploring larger or clinically specialized language models may further improve the quality of hidden representations for diagnostic probing.

Third, DiffDiag estimates symptom relevance and selects informative symptoms for inquiry, but it does not explicitly model complex clinical reasoning processes such as causal disease progression, temporal symptom evolution, or treatment-aware decision making. Future work could incorporate richer medical knowledge and longitudinal patient records to support more comprehensive consultation reasoning.

Finally, although DiffDiag achieves strong performance with a small number of trainable parameters, potential biases in medical datasets and backbone language models cannot be fully eliminated. Therefore, DiffDiag should be viewed as a research prototype rather than a deployable clinical decision system, and further evaluation across diverse populations, institutions, and clinical scenarios is required.

\section*{Ethical Considerations}

We acknowledge that all co-authors of this work are aware of the ACL Code of Ethics and honor the code of conduct. All datasets and derived artifacts in this work are used solely for research purposes. This work aims to advance LLM-based medical consultation by improving symptom inquiry and disease diagnosis, with the goal of supporting, rather than replacing, clinical decision-making.

We recognize several ethical considerations. First, medical consultation is a high-stakes scenario, and automated systems may produce incorrect symptom inquiries or disease predictions. Therefore, DiffDiag should not be deployed as a standalone diagnostic tool, and its outputs require professional clinical oversight. Second, the datasets and backbone language models used in this work may contain biases, which could affect symptom acquisition and diagnostic predictions across different patient groups or clinical contexts. Finally, although our experiments are conducted under controlled benchmark settings, real-world clinical deployment would require rigorous validation, continuous monitoring, and compliance with medical governance and privacy regulations. We hope this work encourages further research on safe and responsible LLM-based medical consultation systems.

\section*{Acknowledgments}
This work is supported by the National Natural Science Foundation of China (No. 62376130 and No. 62402258), Key Research and Development Program of Shandong Province (Major Science and Technology Innovation Project) (No. 2026CXGC010604), Program of New Twenty Policies for Universities of Jinan (No. 202333008), the Pilot Project for Integrated Innovation of Science, Education, and Industry of Qilu University of Technology (Shandong Academy of Sciences) (No. 2025ZDZX01), the Taishan Scholar Program (No. TSQN202507242), the Natural Science Foundation of Shandong Province (No. ZR2024QF099), National Foreign Expert Project (Class S) (No. 111001332220258005), and Shandong Talent Introduction Program (No. WSR2025005).

\bibliography{custom}
\appendix
\clearpage

\startcontents[appendix]
\section*{Appendix Contents}

\begin{tcolorbox}[
    enhanced,
    colback=appendixboxbg,
    colframe=appendixboxline,
    boxrule=0pt,
    borderline={1.0pt}{0pt}{appendixboxline,dash pattern=on 3pt off 2pt},
    arc=4pt,
    left=6pt,
    right=6pt,
    top=5pt,
    bottom=5pt,
    width=\columnwidth
]
\titlecontents{section}
  [1.8em]
  {\vspace{2pt}\bfseries}
  {\contentslabel{1.7em}}
  {}
  {\titlerule*[0.45pc]{.}\contentspage}
  [\vspace{0pt}]

\titlecontents{subsection}
  [2.2em]
  {\vspace{1pt}\small}
  {\contentslabel{2.6em}}
  {}
  {\titlerule*[0.45pc]{.}\contentspage}
  [\vspace{1pt}]
  
\printcontents[appendix]{}{1}{\setcounter{tocdepth}{2}}
\end{tcolorbox}

\section{Additional Experimental Details}
\label{app:Additional_Experimental_Details}

\noindent\textbf{Diffusion implementation.}
For each consultation state, we construct a polarity-aware evidence-state vector 
$\mathbf{e}_t$ and a binary inquiry-history vector $\mathbf{q}_t$ from the current consultation memory. 
The evidence-state vector records the polarities of collected symptoms, while the inquiry-history vector records symptoms that have been observed or inquired about. 
We concatenate them as the condition input:
\begin{equation}
\mathbf{c}_t=[\mathbf{e}_t;\mathbf{q}_t].
\end{equation}
Meanwhile, we construct a target symptom vector $\mathbf{y}^{(t)}$ from the remaining recorded implicit symptoms. 
The condition encoder maps $\mathbf{c}_t$ into the latent condition $\mathbf{z}_t$, and the target encoder maps $\mathbf{y}^{(t)}$ into the clean latent target $\mathbf{u}^{(t)}_0$:
\begin{equation}
\mathbf{z}_t=\mathrm{Enc}_e(\mathbf{c}_t),
\quad
\mathbf{u}^{(t)}_0=\mathrm{Enc}_y(\mathbf{y}^{(t)}).
\end{equation}

The AutoEncoder is trained with a reconstruction objective:
\begin{equation}
\hat{\mathbf{c}}_t
=
\mathrm{Dec}_e(\mathbf{z}_t),
\quad
\hat{\mathbf{y}}^{(t)}
=
\mathrm{Dec}_y(\mathbf{u}^{(t)}_0).
\end{equation}
\begin{equation}
\mathcal{L}_{ae}
=
\left\|
\hat{\mathbf{c}}_t-\mathbf{c}_t
\right\|_2^2
+
\left\|
\hat{\mathbf{y}}^{(t)}-\mathbf{y}^{(t)}
\right\|_2^2.
\end{equation}
This ensures that both the latent consultation condition and the latent target symptoms can be decoded back to symptom-level representations.

The diffusion module adds noise to $\mathbf{u}^{(t)}_0$, and the denoising DNN predicts the clean latent target conditioned on $\mathbf{z}_t$. 
The predicted latent vector is then decoded into symptom-level relevance scores:
\begin{equation}
\hat{\mathbf{y}}^{(t)}
=
\sigma(\mathrm{Dec}_y(\hat{\mathbf{u}}^{(t)}_0)).
\end{equation}
During inference, symptoms already included in $Q_t$ are masked out, and the remaining symptoms are ranked according to their relevance scores.

The AutoEncoder uses an encoder dimension of \texttt{[64]}, \texttt{tanh} activation, and reparameterization. 
The diffusion module adopts the \texttt{x0} prediction objective with a \texttt{linear-var} noise schedule and 40 diffusion steps. 
The noise scale is 0.1, with noise bounds of $1\times10^{-4}$ and $2\times10^{-2}$. 
The AutoEncoder and denoising DNN are optimized with AdamW, using learning rates of $5\times10^{-4}$ and $1\times10^{-4}$, respectively. 
The batch size is 64 and the maximum number of epochs is 300. 
The DNN uses \texttt{mlp\_dims=[64]}, timestep embedding size 10, \texttt{tanh} activation, and dropout rate 0.5.

\noindent\textbf{Diagnostic probe.}
We build the diagnostic probe on a frozen Qwen3-8B representation model with 36 Transformer layers. 
For each dialogue state, the observed positive symptoms, negative symptoms, and candidate disease set are formatted into a diagnostic prompt and fed into the frozen model to extract hidden states. 
We reduce the hidden representations to 256 dimensions with PCA and train a logistic-regression-style linear probe to predict disease probabilities. 
The probe is optimized with AdamW, using a weight decay of $5\times10^{-4}$ and an initial learning rate of $1\times10^{-2}$. 
The batch size is 128 and the number of training epochs is 100. 
Hidden-state extraction is performed with a batch size of 32, and the decoding temperature of the frozen LLM is set to 0. 
The diagnostic confidence threshold is set to 0.85.

\noindent\textbf{Multi-symptom inquiry simulation.}
Besides the single-inquiry setting, DiffDiag-MI allows the doctor agent to ask up to two high-confidence symptoms in one turn when their relevance scores exceed 0.8. 
This setting simulates real clinical consultations, where physicians may check multiple related symptoms within a single turn. 
In our experiments, 58\% of inquiry turns contain two symptoms. 
We use \texttt{gpt-5.4-2026-03-05} as the simulator for doctor-agent response generation, patient-agent response generation, and judge-model symptom-status extraction. 
For two-symptom turns, the patient agent generates a natural response covering both symptoms, and the judge model parses the response into symptom-status pairs. 
To evaluate the reliability of this simulation pipeline, three human annotators sampled 100 dialogue turns and checked the outputs of the doctor agent, patient agent, and judge model. 
The doctor agent and judge model achieved 100\% correctness, while the patient agent achieved 97\% correctness. 
The inter-annotator agreement was high, with Fleiss' $\kappa$ above 0.95 for all three evaluations. 
Annotators were compensated at an hourly rate of \$9.15, which is above the applicable local minimum wage.

\noindent\textbf{Metric computation.}
For symptom recall, both positive and negative implicit symptoms recorded in the dataset are counted as ground-truth informative symptoms. 
A symptom is considered successfully acquired if the model asks about it and the patient simulator returns its recorded positive or negative status. 
Unknown or unrecorded symptoms are not counted as successfully acquired evidence. 
For efficiency evaluation, both training time and inference time include the cost of extracting hidden-state representations from the frozen representation model. 
Therefore, the reported runtime reflects the end-to-end computational cost of our framework rather than only the diffusion or probing module. 
Unless otherwise specified, all reported results are obtained from a single run under the same experimental setting.

\noindent\textbf{Baseline implementation.}
For a fair comparison, we follow the original settings of each baseline whenever applicable. 
For prompt-based diagnosis methods, including UoT and CoD, we use DeepSeek-V4 as the backbone LLM. 
All DP-based baselines follow the same prompt template to avoid performance differences caused by prompt engineering. 
For DDO, we train the model based on Qwen3-8B, which is the same backbone model used in our DiffDiag, ensuring that the comparison mainly reflects the difference in diagnostic strategy rather than model capacity. 

We use all external datasets, models, APIs, and baseline implementations in accordance with their original licenses and terms of use.
\begin{table}[t]
  \centering
  \scriptsize
  \renewcommand{\arraystretch}{1}
  \resizebox{0.8\columnwidth}{!}{%
  \begin{tabular}{lccc}
    \toprule
    \textbf{Method}
    & \multicolumn{1}{c}{\textbf{DAcc}}
    & \multicolumn{1}{c}{\textbf{SRec}}
    & \multicolumn{1}{c}{\textbf{ATurn}} \\
    \midrule

    Diaformer
    & 81.5 & 78.1 & 9.7\\
    Diaformer-MI
    & 82.8 & 79.1 & 9.0 \\
    \textbf{DiffDiag}
    & 82.5 & 81.4 & 10.0 \\
    \textbf{DiffDiag-MI}
    & \textbf{83.5} & \textbf{89.6} & 7.9 \\
    \bottomrule
  \end{tabular}}
\caption{Additional results on the DXY medical consultation dataset. 
Diaformer-MI and DiffDiag-MI denote the 1-2 symptom inquiry variants, where the model can ask one or two high-confidence symptoms within a single turn. 
DAcc, SRec, and ATurn denote diagnosis accuracy, implicit symptom recall, and the average number of symptom inquiry turns, respectively.}
  \label{tab:additional_results_dxy}
\end{table}

\begin{figure}[t]
  \centering
  \includegraphics[width=0.87\linewidth]{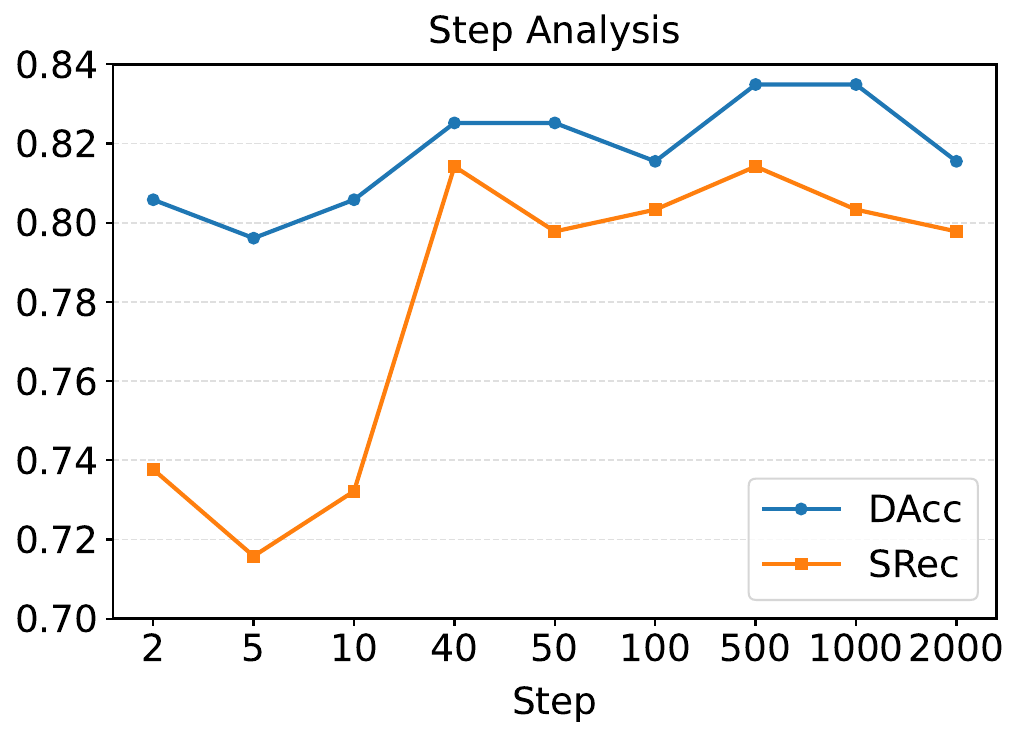}
  \caption{
Effect of the number of diffusion steps on DiffDiag performance on the DXY dataset.
}
  \label{fig:diffusion_steps}
\end{figure}

\section{Additional Experiments}
\label{app:Additional_Experiments}

\subsection{Effect of Multi-symptom Inquiry}
\label{app:Additional_Experiments_1}

To further examine the effect of multi-symptom inquiry, we conduct an exploratory experiment on the DXY dataset. 
We compare DiffDiag with Diaformer, a strong baseline on DXY, under a setting where the doctor agent is allowed to ask up to two symptoms in one turn. 
For Diaformer, we set the symptom-selection threshold to 0.4, resulting in 61\% of dialogue turns containing two symptom inquiries.

As shown in Table~\ref{tab:additional_results_dxy}, asking two symptoms in one turn improves both models. 
This setting increases symptom recall and provides additional evidence for disease prediction. 
Compared with Diaformer, DiffDiag achieves improvements under the same multi-symptom inquiry setting.

\subsection{Effect of Diffusion Steps}
\label{app:Additional_Experiments_2}

To analyze the impact of diffusion steps, we conduct an exploratory experiment on the DXY dataset. 
We vary the number of diffusion steps $K$ over $\{2, 5, 10, 40, 50, 100, 500, 1000, 2000\}$ and report the results in Figure~\ref{fig:diffusion_steps}. 
As shown in the figure, increasing the number of diffusion steps generally improves performance, especially when moving from very small step numbers to moderate ones. 
However, using more steps also introduces additional inference cost. 
Considering both performance and efficiency, we adopt $K=40$ in the main experiments.

\section{Qualitative Examples}
\label{app:Qualitative_Examples}

\subsection{Example of Targeted Symptom Inquiry}

Table~\ref{tab:case_study} presents an example where both the ground-truth disease and the final prediction are pneumonia. 
The initial self-report only mentions fever after treatment for acute laryngitis, which is insufficient to distinguish pneumonia from other candidate diseases. 
Therefore, DiffDiag continues symptom inquiry to collect additional evidence until the diagnostic confidence exceeds the predefined threshold of 0.85.

\noindent\textbf{Symptom inquiry.}
The inquiry process shows that the diffusion-based symptom generator selects clinically relevant symptoms for differential diagnosis. 
Early inquiries focus on respiratory and infection-related evidence, such as cough, sputum, and lung shadow, helping verify whether the patient exhibits a consistent pneumonia pattern. 
Meanwhile, uncertain or negative responses to other symptoms provide additional evidence for excluding competing diseases.

\noindent\textbf{Final diagnosis.}
After the interaction, the collected evidence becomes concentrated around pneumonia, and the diagnostic confidence reaches 0.86. 
This example illustrates how DiffDiag progressively refines disease prediction through targeted symptom acquisition.

\subsection{Example of Robust Symptom Prediction}

Table~\ref{tab:prediction_sequences} compares the prediction sequences before and after replacing the first correctly matched symptom with an intervention symptom. 
The results show that the autoregressive model is more sensitive to early intervention, while DiffDiag remains more stable.

In the first example, after replacing the first matched symptom with \textit{loss of appetite}, DiffDiag still predicts mastitis, with only a slight decrease in valid predictions from 5 to 4. 
In contrast, the autoregressive Diaformer model is strongly affected: its valid predictions drop from 4 to 1, and the final diagnosis changes from mastitis to pneumonia.

The second example shows a similar pattern. 
After replacing the first matched symptom with \textit{low back pain}, DiffDiag still correctly predicts esophagitis, and the number of valid predictions remains unchanged. 
By contrast, Diaformer produces fewer valid predictions and changes the diagnosis from esophagitis to enteritis.

\section{Prompt Templates}
Table~\ref{tab:Diagprompt}, Table~\ref{tab:PatientAgentprompt}, Table~\ref{tab:DoctorAgentprompt}, and Table~\ref{tab:JudgePrompt} present the prompt templates used in DiffDiag. 
Specifically, they correspond to diagnostic probing, patient-agent symptom response, doctor-agent inquiry and diagnosis generation, and judge-model symptom-status extraction, respectively.

\onecolumn
{\small
\begin{longtable}{p{0.96\textwidth}}
\hline
\multicolumn{1}{c}{\textbf{Example of Targeted Symptom Inquiry}} \\[0.5mm]
\hline
  
  \textbf{Self Report (Explicit Symptoms):} The patient is a child with acute laryngitis for five days. After receiving an injection of dexamethasone at the hospital a few days ago, the child started to have fever after returning home. \\
  \textbf{Explicit Symptoms \& Implicit Symptoms:}
   \texttt{\{fever: True, cough: True, sputum: True, lung shadow: True, anorexia: False\}} \\
  \textbf{Disease Label:} pneumonia\\
\textbf{Candidate Diseases:}
\texttt{\detokenize{["hand-foot-and-mouth disease", "allergic rhinitis", "upper respiratory tract infection", "pneumonia", "pediatric diarrhea"]}} \\
  \textbf{Diagnostic Threshold:} 0.85 \\
  \hline

  \rowcolor{gray!15}
  \multicolumn{1}{l}{\textbf{Turn 1}} \\
  \textbf{Predicted Disease:} pneumonia \\
  \textbf{Diagnostic Confidence of Predicted Disease:} 0.21 \\
  \textbf{Diffusion-Predicted Symptom:} [``cough''] \\
  \textbf{Doctor:} Does the baby currently have a cough? \\
  \textbf{Patient:} Yes, there is a cough, occasionally a few coughs. \\
  \textbf{Symptom Status:} True \\
  \hline

  \rowcolor{gray!15}
  \multicolumn{1}{l}{\textbf{Turn 2}} \\
    \textbf{Predicted Disease:} pneumonia \\
  \textbf{Diagnostic Confidence of Predicted Disease:} 0.39 \\
  \textbf{Diffusion-Predicted Symptom:} [``sputum''] \\
  \textbf{Doctor:} Does the baby have sputum now? \\
  \textbf{Patient:} Yes, there is sputum. It feels like there is phlegm in the throat. \\
  \textbf{Symptom Status:} True \\
  \hline

  \rowcolor{gray!15}
  \multicolumn{1}{l}{\textbf{Turn 3}} \\
    \textbf{Predicted Disease:} pneumonia \\
  \textbf{Diagnostic Confidence of Predicted Disease:} 0.68 \\
  \textbf{Diffusion-Predicted Symptom:} [``lung shadow''] \\
  \textbf{Doctor:} Did any recent examination suggest a shadow in the lungs? \\
  \textbf{Patient:} Yes. During the examination, the doctor said there was a shadow in the lungs. \\
  \textbf{Symptom Status:} True \\
  \hline
  
  \rowcolor{gray!15}
  \multicolumn{1}{l}{\textbf{Turn 4}} \\
  \textbf{Predicted Disease:} pneumonia \\
  \textbf{Diagnostic Confidence of Predicted Disease:} 0.82 \\
  \textbf{Diffusion-Predicted Symptom:} [``blisters''] \\
  \textbf{Doctor:} Does the baby have any blisters on the body? \\
  \textbf{Patient:} I have not noticed that. \\
  \textbf{Symptom Status:} Unknown \\
  \hline
  
  \rowcolor{gray!15}
  \multicolumn{1}{l}{\textbf{Turn 5}} \\
  \textbf{Predicted Disease:} pneumonia \\
  \textbf{Diagnostic Confidence of Predicted Disease:} 0.82 \\
  \textbf{Diffusion-Predicted Symptom:} [``anorexia''] \\
  \textbf{Doctor:} Does the baby have anorexia? \\
  \textbf{Patient:} No obvious anorexia. The baby can still eat some food. \\
  \textbf{Symptom Status:} False \\
  \hline

  \rowcolor{gray!15}
  \multicolumn{1}{l}{\textbf{Final Assessment}} \\
  \textbf{Predicted Disease:} pneumonia \\
  \textbf{Diagnostic Confidence of Predicted Disease:} 0.86 \\
  \textbf{Doctor:} Based on the current fever, cough, sputum, and lung shadow, the baby may have pneumonia. It is recommended to go to the hospital for further confirmation of the condition. \\
  \hline

\caption{An example consultation generated by DiffDiag. \textit{True}, \textit{False}, and \textit{Unknown} indicate symptom presence, absence, and uncertainty, respectively.}
  \label{tab:case_study}
\end{longtable}
}
\twocolumn

\begin{table*}[t]
\centering
\small
\renewcommand{\arraystretch}{1.35}
\begin{tabularx}{\textwidth}{c c X c}
\toprule
Method & Sequence & Predicted symptom-state sequence & Disease \\
\midrule

\multicolumn{4}{c}{\textbf{Case 1}} \\
\midrule

\multicolumn{2}{c}{Answer}
& \underline{Breast distension and pain}(T), Throat discomfort(F), Cough(F), Nasal congestion(T), Fever(T), Sputum production(T)
& Mastitis \\
\cmidrule(lr){1-4}

DiffDiag
& Original
& Fever(T), Cough(F), Vomiting(U), Throat discomfort(F), Runny nose(U), Nasal congestion(T), Chest tightness(U), Headache(U), Abdominal pain(U), Sputum production(T)
& Mastitis \\
\cmidrule(lr){2-4}

& Rep.-1st
& \textbf{\emph{Loss of appetite}}(T), Sputum production(T), Vomiting(U), Runny nose(U), Throat discomfort(F), Chest tightness(U), Dizziness(U), Nasal congestion(T), Nausea(U)
& Mastitis \\
\cmidrule(lr){1-4}

Diaformer
& Original
& Fever(T), Chills(U), Headache(U), Abdominal pain(U), Throat discomfort(F), Cough(F), Runny nose(U), Sputum production(T), Chest tightness and dyspnea(U)
& Mastitis \\
\cmidrule(lr){2-4}

& Rep.-1st
& \textbf{\emph{Loss of appetite}}(T), Abdominal pain(U), Vomiting(U), Chills(U), Dizziness(U), Headache(U), Runny nose(U)
& Pneumonia \\

\midrule

\multicolumn{4}{c}{\textbf{Case 2}} \\
\midrule

\multicolumn{2}{c}{Answer}
& \underline{Retrosternal burning sensation}(T), Vomiting(F), Nausea(F), Abdominal pain(T), Acid reflux(T)
& Esophagitis \\
\cmidrule(lr){1-4}

DiffDiag
& Original
& Cough(U), Vomiting(F), Nasal congestion(U), Chest tightness(U), Headache(U), Abdominal pain(T), Sputum production(U), Diarrhea(U), Nausea(F), Acid reflux(T)
& Esophagitis \\
\cmidrule(lr){2-4}

& Rep.-1st
& Cough(U), \textbf{\emph{Low back pain}}(F), Acid reflux(T), Throat discomfort(U), Runny nose(U), Dizziness(U), Sputum production(U), Nausea(F), Abdominal pain(T)
& Esophagitis \\
\cmidrule(lr){1-4}

Diaformer
& Original
& Abdominal pain(T), Acid reflux(T), Vomiting(F), Nausea(F), Abdominal bloating(U), Retrosternal pain(U), Throat discomfort(U)
& Esophagitis \\
\cmidrule(lr){2-4}

& Rep.-1st
& \textbf{\emph{Low back pain}}(T), Dizziness(U), Headache(U), Abdominal pain(U), Acid reflux(T), Abdominal bloating(U), Throat discomfort(U), Retrosternal pain(U)
& Enteritis \\

\bottomrule
\end{tabularx}

\vspace{2mm}
\footnotesize
\caption{Prediction sequences before and after early symptom intervention. \textit{Original} denotes the original sequence, and \textit{Rep.-1st} denotes the regenerated sequence after replacing the first correctly matched symptom with the highlighted intervention symptom. The underlined symptom in \textit{Answer} denotes the explicit symptom.}
\label{tab:prediction_sequences}
\end{table*}

\begin{table*}[t]
\centering
\small
\setlength{\tabcolsep}{5pt}
\renewcommand{\arraystretch}{1.18}

\begin{tabular}{
>{\raggedright\arraybackslash}p{0.18\textwidth}
>{\raggedright\arraybackslash}p{0.76\textwidth}
}
\hline
\textbf{Field} & \textbf{Prompt Content} \\
\hline

\textbf{Task}
&
The probe is required to perform disease diagnosis based on the observed positive symptoms, negative symptoms, and the given candidate disease set.
\\
\cdashlinelr{1-2}

\textbf{Input Slots}
&
\textbf{Positive symptoms:} \textit{\{positive\_symptoms\}} \newline
\textbf{Negative symptoms:} \textit{\{negative\_symptoms\}} \newline
\textbf{Candidate disease set:} \textit{\{disease\_set\}}
\\
\cdashlinelr{1-2}

\textbf{System Prompt}
&
You are an experienced medical expert.
\\
\cdashlinelr{1-2}

\textbf{User Prompt}
&
The following information is provided to you: \newline
\newline
\#\# Patient Symptom Presentation \newline
\newline
Symptoms present in the patient: \textit{\{positive\_symptoms\}}. \newline
\newline
Symptoms absent in the patient: \textit{\{negative\_symptoms\}}. \newline
\newline
\#\# Candidate disease set: \textit{\{disease\_set\}} \newline
\newline
Please determine which disease in the candidate disease set the patient is most likely to have based on the patient's symptom presentation. Directly output the diagnosis result only, without any additional content.
\\
\cdashlinelr{1-2}

\textbf{Output Requirement}
&
The model should directly output the predicted disease only. No additional explanation, reasoning process, or irrelevant content should be included.
\\
\hline
\end{tabular}

\caption{Prompt template for probe-based disease diagnosis in DiffDiag.}
\label{tab:Diagprompt}
\end{table*}

\begin{table*}[t]
\centering
\small
\setlength{\tabcolsep}{5pt}
\renewcommand{\arraystretch}{1.18}

\begin{tabular}{
>{\raggedright\arraybackslash}p{0.18\textwidth}
>{\raggedright\arraybackslash}p{0.76\textwidth}
}
\hline
\textbf{Field} & \textbf{Prompt Content} \\
\hline

\textbf{Task}
&
The patient agent is required to act as either the patient or the patient's guardian and answer the doctor's symptom inquiry according to the provided self-report, positive symptom list, and negative symptom list.
\\
\cdashlinelr{1-2}

\textbf{Input Slots}
&
\textbf{Patient self-report:} \textit{\{Self-report\_text\}} \newline
\textbf{Positive symptoms:} \textit{\{positive\_symptoms\}} \newline
\textbf{Negative symptoms:} \textit{\{negative\_symptoms\}} \newline
\textbf{Doctor query:} \textit{\{doctor\_query\}}
\\
\cdashlinelr{1-2}

\textbf{System Prompt}
&
You are a patient agent. Your role is to act as either the patient or the patient's guardian. You should answer the doctor's questions according to the given patient self-report, positive symptom list, and negative symptom list.
\\
\cdashlinelr{1-2}

\textbf{User Prompt}
&
The patient information is as follows: \newline
\newline
\#\# Patient Self-report: \textit{\{Self-report\_text\}} \newline
\newline
\#\# Positive Symptoms: \textit{\{positive\_symptoms\}} \newline
\newline
\#\# Negative Symptoms: \textit{\{negative\_symptoms\}} \newline
\newline
\#\# Symptom Asked by the Doctor: \textit{\{doctor\_query\}} \newline
\newline
Please answer the doctor's question according to the positive and negative symptom lists. \newline
\newline
Rules: \newline
1. If the asked symptom is in the positive symptom list, answer ``yes'' or provide a brief natural description. \newline
2. If the asked symptom is in the negative symptom list, answer ``no'' or provide a brief natural description indicating its absence. \newline
3. If the asked symptom is not included in either list, answer ``unknown'' or provide a brief natural response indicating uncertainty, such as not knowing or not noticing it. \newline
4. Do not add any information that is not provided.
\\
\cdashlinelr{1-2}

\textbf{Output Requirement}
&
The patient agent should directly answer the doctor's question in a concise and natural way. The response must be consistent with the provided symptom lists and should not introduce any unsupported information.
\\
\hline
\end{tabular}

\caption{Prompt template for patient-agent symptom response in DiffDiag.}
\label{tab:PatientAgentprompt}
\end{table*}

\begin{table*}[t]
\centering
\small
\setlength{\tabcolsep}{5pt}
\renewcommand{\arraystretch}{1.18}

\begin{tabular}{
>{\raggedright\arraybackslash}p{0.18\textwidth}
>{\raggedright\arraybackslash}p{0.76\textwidth}
}
\hline
\textbf{Field} & \textbf{Prompt Content} \\
\hline

\textbf{Task}
&
The doctor agent is required to either conduct symptom inquiry according to the provided symptom list or provide a brief diagnostic response according to the next-step decision.
\\
\cdashlinelr{1-2}

\textbf{Input Slots}
&
\textbf{Patient responses:} \textit{\{patient\_responses\}} \newline
\textbf{Known positive symptoms:} \textit{\{positive\_symptoms\}} \newline
\textbf{Known negative symptoms:} \textit{\{negative\_symptoms\}} \newline
\textbf{Symptoms to ask:} \textit{\{symptoms\_to\_ask\}} \newline
\textbf{Final diagnosis:} \textit{\{final\_diagnosis\}}
\\
\cdashlinelr{1-2}

\textbf{System Prompt}
&
You are a doctor agent. Your task is to conduct symptom inquiry or provide a brief diagnostic response according to the patient's responses, known symptom information, and the next-step decision provided by the system.
\\
\cdashlinelr{1-2}

\textbf{User Prompt}
&
The current consultation information is as follows: \newline
\newline
\#\# Patient Responses: \textit{\{patient\_responses\}} \newline
\newline
\#\# Known Positive Symptoms: \textit{\{positive\_symptoms\}} \newline
\newline
\#\# Known Negative Symptoms: \textit{\{negative\_symptoms\}} \newline
\newline
\#\# Symptoms to Ask: \textit{\{symptoms\_to\_ask\}} \newline
\newline
\#\# Final Diagnosis: \textit{\{final\_diagnosis\}} \newline
\newline
Please generate the doctor's response according to the next-step decision. \newline
\newline
Rules: \newline
1. If \textit{\{symptoms\_to\_ask\}} is not empty, ask only about the symptoms in \textit{\{symptoms\_to\_ask\}}. \newline
2. If multiple symptoms are provided, ask them naturally either one by one or in a combined question. \newline
3. If \textit{\{symptoms\_to\_ask\}} is empty and \textit{\{final\_diagnosis\}} is provided, provide a brief diagnostic response that states the final diagnosis and may include a concise recommendation for further medical confirmation or follow-up. \newline
4. Do not ask about symptoms outside the provided symptom list. \newline
5. Do not add any medical evidence that is not provided. 
\\
\cdashlinelr{1-2}

\textbf{Output Requirement}
&
The doctor agent should directly output either the next symptom inquiry or the final diagnosis. No reasoning process, unsupported evidence, or extra explanation should be included.
\\
\hline
\end{tabular}

\caption{Prompt template for doctor-agent symptom inquiry and diagnostic response in DiffDiag.}
\label{tab:DoctorAgentprompt}
\end{table*}

\begin{table*}[t]
\centering
\small
\setlength{\tabcolsep}{5pt}
\renewcommand{\arraystretch}{1.18}

\begin{tabular}{
>{\raggedright\arraybackslash}p{0.18\textwidth}
>{\raggedright\arraybackslash}p{0.76\textwidth}
}
\hline
\textbf{Field} & \textbf{Prompt Content} \\
\hline

\textbf{Task}
&
The judge model is required to extract symptom-status pairs from the doctor's symptom inquiry and the patient's response. The extracted result should indicate whether each queried symptom is present, absent, or unknown according to the patient's answer.
\\
\cdashlinelr{1-2}

\textbf{Input Slots}
&
\textbf{Doctor query:} \textit{\{doctor\_query\}} \newline
\textbf{Patient response:} \textit{\{patient\_response\}} \newline
\textbf{Queried symptoms:} \textit{\{queried\_symptoms\}}
\\
\cdashlinelr{1-2}

\textbf{System Prompt}
&
You are a judge model for medical dialogue parsing. Your task is to accurately convert the patient's natural-language response into structured symptom-status pairs according to the doctor's queried symptoms.
\\
\cdashlinelr{1-2}

\textbf{User Prompt}
&
The current dialogue turn is as follows: \newline
\newline
\#\# Doctor Query: \textit{\{doctor\_query\}} \newline
\newline
\#\# Patient Response: \textit{\{patient\_response\}} \newline
\newline
\#\# Queried Symptoms: \textit{\{queried\_symptoms\}} \newline
\newline
Please extract the status of each queried symptom from the patient's response. \newline
\newline
Rules: \newline
1. Only extract symptoms that appear in \textit{\{queried\_symptoms\}}. \newline
2. If the patient clearly confirms a symptom, set its status to ``positive''. \newline
3. If the patient clearly denies a symptom, set its status to ``negative''. \newline
4. If the patient is uncertain, does not know, has not noticed, or gives an irrelevant answer, set its status to ``unknown''. \newline
5. Do not infer symptoms that are not explicitly supported by the patient's response. \newline
6. If multiple symptoms are queried in the same doctor query, output one symptom-status pair for each queried symptom. \newline
7. Use the exact symptom names provided in \textit{\{queried\_symptoms\}}.
\\
\cdashlinelr{1-2}

\textbf{Output Requirement}
&
The judge model should directly output a JSON object only, without any explanation or additional text. The output format should be: \newline
\newline
\texttt{\{} \quad \texttt{"symptom\_status": [} \newline
\quad\quad \texttt{\{"symptom": "symptom\_name", "status": "positive/negative/unknown"\}} \newline
\quad \texttt{]} 
\texttt{\}}
\\
\hline
\end{tabular}

\caption{Prompt template for judge-model symptom-status extraction in DiffDiag.}
\label{tab:JudgePrompt}
\end{table*}

\end{document}